\documentclass[letterpaper]{article} 
\usepackage{aaai2027}  
\usepackage[hyphens]{url}  
\usepackage{graphicx} 
\usepackage{natbib}  
\usepackage{caption} 
\usepackage{amsmath}
\usepackage{amssymb}
\usepackage{multirow}
\newcommand{\method}{\textsc{FORGE}}
\usepackage{booktabs}

\usepackage{color}
\definecolor{repoblue}{rgb}{0.04,0.28,0.52}
\newcommand{\repository}{\leavevmode\pdfstartlink attr{/Border [0 0 0]} user{/Subtype /Link /A << /S /URI /URI (https://github.com/ReicheAnimation/ns_drive) >>}\textcolor{repoblue}{\textbf{Code}\enspace\texttt{https://github.com/ReicheAnimation/ns\_drive}}\pdfendlink}
\title{FORGE: Towards Adaptive Symbolic Learning for Multimodal Neuro-Symbolic System with Hierarchical Action}
\author{
    Zihao Deng$^{\rm 1, \rm 2}$, Peijun Ye$^{\rm 1}$\corresponding, Renrui Zhang$^{\rm 1, \rm 2}$,
    Jinyi Huang$^{\rm 3}$, Yisheng Lv$^{\rm 1}$, Shanguang Chen$^{\rm 4}$\corresponding
}
\affiliations{
    \textsuperscript{\rm 1}Institute of Automation, Chinese Academy of Sciences, Beijing 100190, China\\
    \textsuperscript{\rm 2}School of Artificial Intelligence, University of Chinese Academy of Sciences, Beijing 101408, China\\
    \textsuperscript{\rm 3}The Key Laboratory of Road and Traffic Engineering of the Ministry of Education, Tongji University, Shanghai 201804, China\\
    \textsuperscript{\rm 4}National Key Laboratory of Human Factors Engineering, Beijing 100094, China
    
    peijun.ye@ia.ac.cn, Shanguang\_chen@126.com\\[2pt]{\small\repository}
    
}

\begin{document}

\maketitle

\begin{abstract}
Neuro-symbolic systems have largely focused on deriving symbolic answers from a predefined knowledge base or neural network, leaving open how explicit knowledge can be adaptively acquired from unstructured experience, grounded in multimodal observations, and realized as continuous actions. We present \method, an adaptive multimodal neuro-symbolic learning paradigm that uses an expandable production-rule system as a persistent interface between multimodal perception and action generation. A four-stage auto-formalization workflow first converts natural-language experience into a proposition catalog and typed production rules to form a knowledge base, allowing new propositions to be introduced when the existing vocabulary is insufficient. At inference, a vision-language model performs next-token prediction to instantiate rule antecedents. A knowledge base then retrieves compatible rules and arbitrates them using learned utilities, producing symbolic decisions that condition every denoising step of a diffusion-transformer action generator. We instantiate \method~ for autonomous-driving trajectory planning. From the DriveLMM-o1 dataset, the workflow extracts 5,678 template-specific rules to construct a driving knowledge base, while a Qwen3.5-4B model is trained for multimodal proposition grounding. On the nuScenes open-loop planning benchmark, \method~ achieves average collision rates of 0.23\% under the UniAD metric and 0.09\% under the ST-P3 metric, demonstrating competitive planning performance while retaining an explicit, inspectable, and extensible trace from natural-language knowledge to continuous trajectories.
\end{abstract}

\section{Introduction}
Neuro-symbolic learning seeks to combine neural perception with explicit knowledge representation and systematic inference \citep{garcez2015neural}. Representative systems integrate neural predicates with a supplied logic program \citep{manhaeve2019deepproblog}, execute programs over structured scene representations \citep{yi2018neural}, or predict a set of concepts provided at training time \citep{koh2020concept}. These designs make reasoning more compositional and inspectable, but they commonly operate through a closed symbolic interface: the predicate inventory, concept vocabulary, ontology, or program library is specified by human designers before learning. New observations can instantiate the available symbols, yet experience that falls outside this schema cannot be retained without revising the representation itself. Many systems also reason from structured facts, object attributes, or concept labels and terminate in a discrete answer \citep{deng2026nl2ca}, which is close to classical symbolic systems like ACT-R and Soar \citep{anderson2014atomic,laird2019soar}. A broader challenge is therefore to acquire and expand symbolic knowledge from unstructured experience, ground it in raw multimodal observations, and use the inferred knowledge beyond discrete prediction \citep{yang2025neuro}.

\begin{figure*}[t]
\centering
\includegraphics[width=\textwidth]{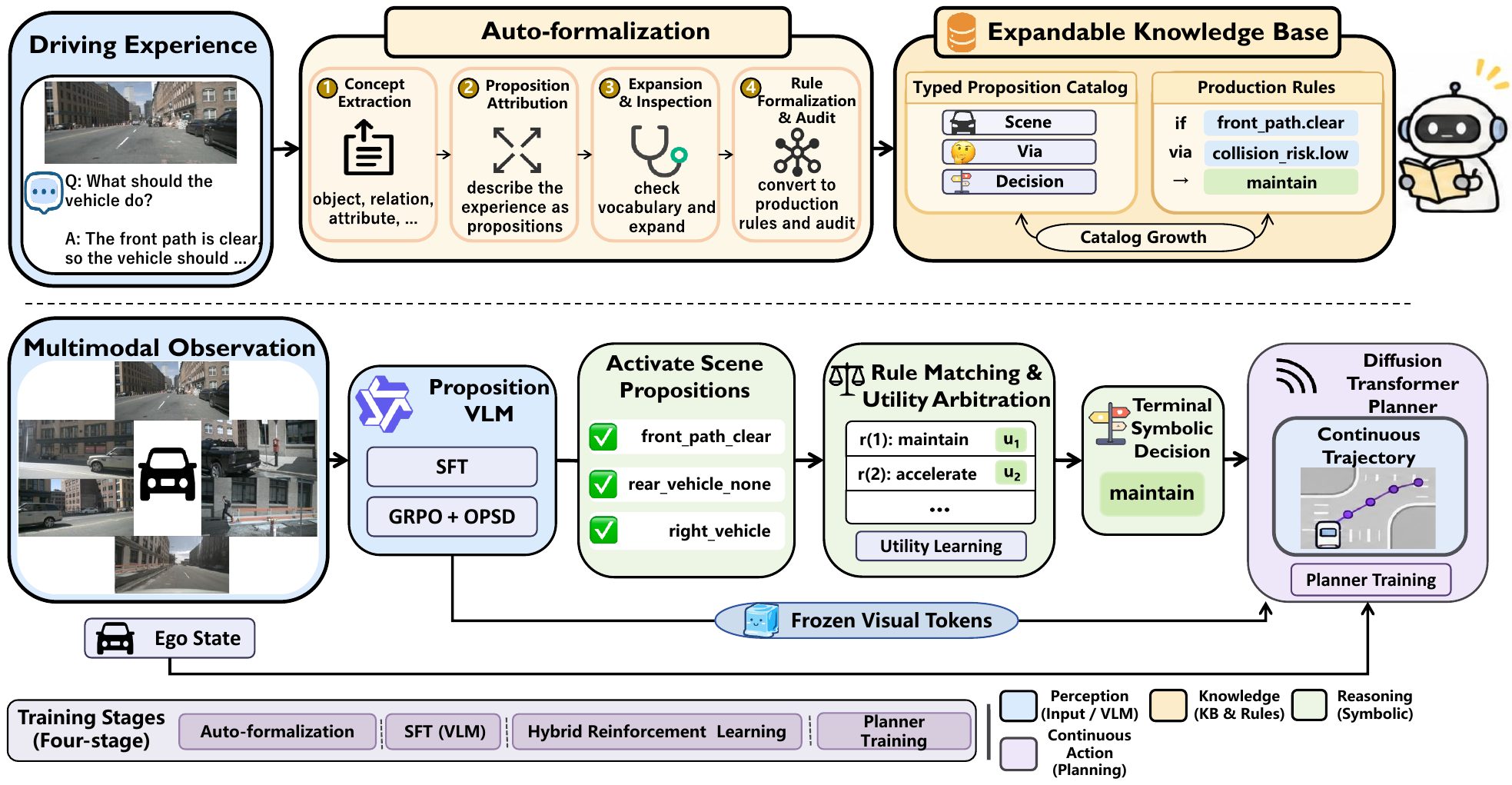}
\caption{Overview of \method{}. The auto-formalization workflow converts multimodal reasoning traces into a typed proposition catalog and knowledge base for training. At inference, the knowledge base reasons over predicted scene propositions and learned utilities, and a diffusion planner renders the selected decision as a continuous trajectory. }
\label{fig:pipeline}
\end{figure*}

Autonomous driving provides a demanding application for this problem because driving behavior is both perception-intensive and knowledge-rich. Classical autonomous vehicles already used explicit structure to separate mission, behavioral, and motion planning; for example, Boss reasoned about road networks, intersection precedence, lane changes, and recovery behaviors in the DARPA Urban Challenge \citep{urmson2008autonomous}. Knowledge-based driving systems have also represented maps, paths, perceived environments, and intersection policies with ontologies \citep{zhao2017ontology}, while logical axioms and rule reasoners have been used to formalize and recognize critical traffic situations \citep{westhofen2022using}. Such systems show that explicit knowledge can make driving decisions modular and auditable \citep{li2024interpretable}. Their coverage, however, is bounded by manually engineered concepts, rules, and interfaces, which are costly to maintain as scenarios and safety objectives evolve.

Modern learning-based planners address this problem by learning rich representations directly from sensor data and generating trajectories without a hand-built decision stack \citep{hu2023planning,jiang2023vad}. Language-guided driving models further introduce natural-language reasoning and large-model knowledge into planning \citep{mao2023gpt,zhou2026opendrivevla}. Neuro-symbolic driving programs demonstrate that symbolic priors can support interpretable high-level decisions, but still search within a predefined domain-specific language and operation set \citep{sun2021nsps}. Taken together, these works expose a knowledge-to-action gap. An ideal system should be able to extend its explicit knowledge when new experience cannot be expressed by the current knowledge base, ground that knowledge in raw multi-camera observations, and carry the selected knowledge into continuous trajectory generation. Existing approaches typically address only part of this path, leaving knowledge acquisition, multimodal grounding, symbolic arbitration, and action generation separated by fixed or implicit interfaces \citep{zhao2025survey}.

We introduce \method{} (\textbf{F}ormalizing \textbf{O}pen-Ended \textbf{R}ules for \textbf{G}rounded \textbf{E}xecution), a neuro-symbolic framework with an incrementally extensible symbolic layer. An auto-formalization workflow converts natural-language driving experience into typed production rules. When the current catalog is not sufficient to express a rule, the workflow proposes and consolidates new propositions before storing the rule in a persistent knowledge base built upon the classical ACT-R architecture. Learned rule utilities provide a complementary form of adaptation by revising the relative preference among compatible rules. Here, incremental extensibility refers to growth and adaptation of the explicit knowledge layer, especially the dynamic expansion of the proposition set used to construct the knowledge base.

\method{} then realizes a multimodal knowledge-to-action path. A vision-language model grounds scene propositions from visual input; the knowledge base retrieves rules whose antecedents are compatible with the grounded scene; learned utilities arbitrate among the retrieved rules to select a terminal symbolic decision; and that decision instructs the output of a neural planner. The intermediate propositions, matched rules, utilities, and selected decision remain available for inspection, while the final output is a continuous action sequence rather than a symbolic answer. We instantiate this framework in autonomous driving and evaluate the complete path at three levels: proposition grounding, symbolic decision inference, and nuScenes open-loop trajectory planning. The planning experiments compare against established baselines and use symbolic-slot and rule-utility ablations to measure how explicit knowledge selection changes displacement and collision metrics under the reported open-loop metrics.

Our contributions are threefold:
\begin{itemize}
\item We develop an incrementally extensible symbolic learning workflow that converts unstructured natural-language experience into typed propositions and persistent production rules, while adapting rule preferences through learned utilities, distinguishing our approach from prior work that relies on a predefined proposition set or human-crafted knowledge base.
\item We introduce a novel multimodal knowledge-to-action architecture that grounds rule antecedents in multi-camera observations, performs utility-based symbolic inference, and conditions continuous diffusion planning on the selected symbolic decision.
\item We provide an evaluation spanning proposition recognition, terminal decision inference, and open-loop trajectory planning, with baseline comparisons and ablations that connect symbolic knowledge selection to downstream planning metrics. Results show that our model achieves outstanding performance on the benchmark.
\end{itemize}

\section{Related Work}
\paragraph{Neuro-symbolic reasoning.}

Neuro-symbolic reasoning aims to combine the learning capabilities of neural networks with the explicit reasoning capabilities of symbolic systems. Existing approaches for large language models (LLMs) can be categorized into three paradigms \citep{yang2025neuro}. 

\textbf{Symbolic-to-LLM} methods use symbolic systems to generate data or knowledge for training LLMs. AlphaGeometry \citep{trinh2024solving} employs a symbolic deduction engine to generate geometric proofs and trains an LLM to produce auxiliary constructions and proof steps. LOGIPT \citep{feng2023language} uses a logic solver to generate deductive reasoning traces and fine-tunes an LLM to imitate the solver, thereby improving its logical reasoning ability. 

\textbf{LLM-to-Symbolic} methods use LLMs as interfaces that translate tasks into representations executable by specialized symbolic systems. LogicLM \citep{pan2023logic} converts natural-language logic problems into first-order logic formulas, while satisfiability checking and deduction are delegated to logic solvers or first-order theorem provers. ToRA \citep{gou2024tora} targets mathematical reasoning by integrating LLMs with computational libraries, code execution tools, and symbolic solvers. 

\textbf{LLM+Symbolic} methods integrate language models and symbolic modules within a unified framework. LogicGuide \citep{poesia2023certified} constrains intermediate reasoning to a formal logic system, ensuring that each step follows valid transformation rules. OreoLM \cite{hu2022empowering} connects a knowledge-graph-based symbolic reasoning module with a language model and enables information exchange through internal knowledge interaction layers. Despite substantial progress, existing neuro-symbolic systems typically rely on predefined symbolic intermediate representations and remain largely limited to language-centric tasks \citep{yang2025neuro}.

\paragraph{Trajectory planning for autonomous driving.}

Trajectory planning is a critical task in autonomous driving, requiring a model to generate smooth and feasible trajectories conditioned on the vehicle state, local environmental observations, and a global route reference \citep{dong2025end}.

Early approaches decoupled planning from perception and decision-making, resulting in modular pipelines \citep{peng2020first}. Subsequent end-to-end methods sought to directly map raw sensor inputs to planned trajectories using a unified model. ST-P3 \citep{hu2022st} and UniAD \citep{hu2023planning} achieved notable early success by integrating bird's-eye-view perception with multiple auxiliary tasks, while VAD \citep{jiang2023vad} introduced vectorized scene representations and probabilistic planning mechanisms. 

With recent advances in VLMs, vision language action (VLA) models have also been adopted for autonomous driving. LMDrive \citep{shao2024lmdrive} pioneered a closed-loop VLA driving system, whereas OmniDrive \citep{wang2025omnidrive} and ORION \citep{fu2025orion} combined 3D perception with language-based reasoning to improve long-horizon driving stability. OpenDriveVLA \citep{zhou2026opendrivevla} further proposed hierarchical vision language alignment and driving instruction tuning to facilitate cross-modal knowledge transfer. Overall, trajectory planners for autonomous driving have gradually evolved into intelligent agents with increasingly strong reasoning capabilities. However, their driving knowledge remains implicitly encoded in model parameters and lacks an explicit, structured representation.

\section{Method}
\subsection{Overview}
Our method consists of four stages: (1) formalize production rules from natural-language reasoning; (2) train a multimodal proposition model to predict rule antecedents from images; (3) refine the proposition model and rule utilities with hybrid reinforcement learning; and (4) train a neural planner conditioned on the terminal symbolic decision. This decomposition preserves an explicit interface between perception, inference, and action. Details can be found in Figure~\ref{fig:pipeline}.

\subsection{Auto-Formalizing Production Rules}
The formalization pipeline converts natural-language causal reasoning chains into symbolic production rules. Unlike approaches that assume a fixed proposition vocabulary, the workflow may propose new propositions when the existing catalog cannot represent a key concept.

The workflow has four main stages. First, an LLM extracts concepts and causal relations from each reasoning trace, classifying concepts as \textit{scene}, \textit{via}, or \textit{decision}. \textit{Scene} propositions describe perceptual evidence, \textit{via} propositions capture intermediate reasoning, and \textit{decision} propositions specify terminal actions. They follow the typed structure
\begin{equation}
\mathit{scene} \rightarrow \mathit{via} \rightarrow \mathit{decision}.
\end{equation}
Second, an attribution node maps the extracted concepts to existing propositions and identifies concepts that require new symbols. Third, an inspector LLM node accepts or rejects the proposed additions to balance vocabulary compactness against semantic coverage. Finally, the accepted mappings and causal relations are formalized into production rules, and an audit LLM node checks the full trace for inconsistencies. The resulting rule base remains editable and can be expanded without encoding every piece of knowledge in neural parameters.

The workflow formalizes text in an online-like manner. The initial vocabulary contains only a single example proposition for each type. As the extraction process progresses, the LLM can dynamically expand the vocabulary.

\subsection{Multimodal Proposition Model}
We train a vision-language model to predict active \textit{scene} propositions from raw multi-camera observations. Given visual input $I$ and target proposition sequence $\mathbf{y}=(y_1,\ldots,y_T)$, the model factorizes
\begin{equation}
p_\theta(\mathbf{y}\mid I)=\prod_{t=1}^{T}p_\theta(y_t\mid I,\mathbf{y}_{<t}).
\end{equation}
Each proposition is represented by a dedicated vocabulary token rather than an unconstrained natural-language phrase. This representation prevents the decoder from inventing out-of-catalog proposition names and enables constrained parsing. The sequence is delimited by special tokens.

Initial training performs standard supervised fine-tuning (SFT) by minimizing the cross-entropy over the target sequence: 
\begin{equation}
\mathcal{L}_{\text{SFT}}(\theta)=-\frac{1}{N}\sum_{i=1}^{N}\sum_{t=1}^{T_i}
\log p_\theta\!\left(y_t^{(i)}\mid I^{(i)},y_{<t}^{(i)}\right).
\end{equation}

\begin{figure}[t]
    \centering
    \includegraphics[width=\columnwidth]{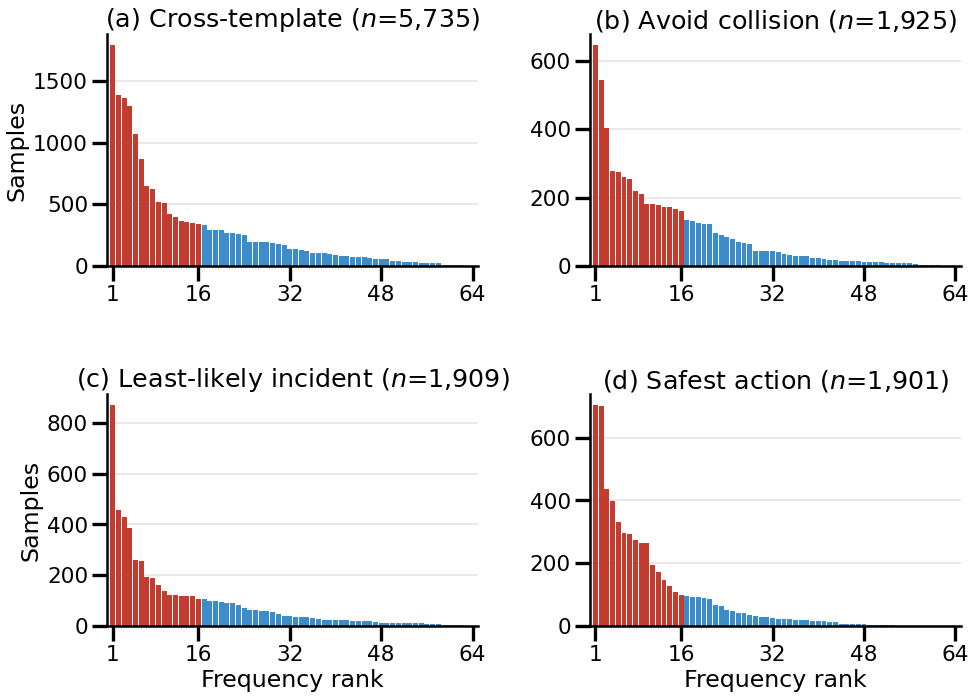}
    \caption{Sample-level proposition-frequency distributions for the cross-template corpus and the three individual templates. Within each panel, propositions are sorted by decreasing frequency; red bars mark the top 16 and blue bars denote the remaining propositions.}
    \label{fig:prop_frequency}
\end{figure}

\newcommand{\groundingtables}{%
\begin{table}[!t]
\centering
\small
\setlength{\tabcolsep}{3pt}
\begin{tabular}{llccc}
\toprule
Training & Decoding & Precision & Recall & F1 \\
\midrule
SFT & Greedy & 0.416 & 0.394 & 0.404 \\
OPSD+GRPO & Greedy & 0.498 & 0.449 & 0.472 \\
OPSD+GRPO & Beam search & \textbf{0.504} & 0.442 & 0.471 \\
OPSD+GRPO & Majority vote & 0.466 & \textbf{0.504} & \textbf{0.482} \\
\bottomrule
\end{tabular}
\caption{Proposition prediction on the test split. All OPSD+GRPO rows use the same checkpoint and differ only in decoding.}
\label{tab:rlvr_vs_sft}
\end{table}

\begin{table}[!t]
\centering
\small
\setlength{\tabcolsep}{4pt}
\begin{tabular}{lcccc}
\toprule
Template & $K$ & Precision & Recall & F1 \\
\midrule
\multirow{3}{*}{\texttt{avoid\_collision}}
 & 8 & 0.433 & 0.638 & \textbf{0.516} \\
 & 12 & 0.434 & 0.585 & 0.499 \\
 & 16 & 0.420 & 0.569 & 0.483 \\
\midrule
\multirow{3}{*}{\texttt{least\_likely}}
 & 8 & 0.511 & 0.793 & \textbf{0.621} \\
 & 12 & 0.505 & 0.694 & 0.585 \\
 & 16 & 0.500 & 0.618 & 0.553 \\
\midrule
\multirow{3}{*}{\texttt{safest\_action}}
 & 8 & 0.509 & 0.770 & \textbf{0.613} \\
 & 12 & 0.488 & 0.717 & 0.581 \\
 & 16 & 0.485 & 0.679 & 0.566 \\
\bottomrule
\end{tabular}
\caption{Per-template proposition prediction with top-$K$ gating and majority voting.}
\label{tab:topk_majvote}
\end{table}
}

\newcommand{\groundingtablethree}{%
\begin{table}[!t]
\centering
\small
\setlength{\tabcolsep}{2.5pt}
\begin{tabular}{llcccc}
\toprule
Gate & Utilities & Prec. & Rec. & F1 & No match \\
\midrule
Full & Zero & 0.5469 & 0.5465 & 0.5467 & 0.1\% \\
Top-16 & Zero & 0.6346 & 0.6241 & 0.6298 & 1.5\% \\
Top-12 & Zero & 0.6491 & 0.6221 & 0.6353 & 4.1\% \\
Top-8 & Zero & 0.6353 & 0.5899 & 0.6118 & 7.2\% \\
\midrule
Full & Learned & 0.7401 & \textbf{0.7395} & 0.7398 & 0.1\% \\
Top-16 & Learned & \textbf{0.7461} & 0.7350 & \textbf{0.7405} & 1.5\% \\
Top-12 & Learned & 0.7415 & 0.7107 & 0.7258 & 4.1\% \\
Top-8 & Learned & 0.7341 & 0.6816 & 0.7069 & 7.2\% \\
\bottomrule
\end{tabular}
\caption{Terminal decision prediction under proposition gating and rule utilities. ``No match'' denotes cases with no compatible rule.}
\label{tab:kb_inference}
\end{table}
}

\subsection{Hybrid Reinforcement Learning}
In the next phase, the proposition model is allowed to generate a chain-of-thought prefix before the final proposition sequence. We combine two post-training methods to refine this reasoning trajectory: On-Policy Self-Distillation (OPSD) \citep{zhao2026self} and Group Relative Policy Optimization (GRPO) \citep{guo2025deepseek}. In OPSD, the same initial model defines a student conditioned on input $x$ and a frozen teacher additionally conditioned on ground-truth propositions $p^*$. For a student rollout $\hat{\mathbf{y}}$, the loss is
\begin{equation}
\begin{split}
\mathcal{L}_{\text{OPSD}}
={}& \mathbb{E}_{\hat{\mathbf{y}} \sim p_S(\cdot \mid x)}
\sum_{n=1}^{N} \\
&D\!\left[
p_T(\cdot \mid x,p^*, \hat{\mathbf{y}}_{<n})
\;\big\|\;
p_S(\cdot \mid x, \hat{\mathbf{y}}_{<n})
\right].
\end{split}
\end{equation}
This transfers dense privileged-context information on prefixes encountered by the student. In practice, we instantiate $D$ as the reverse KL divergence. GRPO complements it with sequence-level rewards for proposition-set accuracy, format validity, and reasoning structure. Its loss is
\begin{equation}
\begin{split}
\mathcal{L}_{\text{GRPO}}
&=
-
\mathbb{E}_{x,\{\mathbf{y}^{(i)}\}}
\frac{1}{G}\sum_{i=1}^{G}
\\
&\quad
\min\!\left(
\frac{\pi_\theta(\mathbf{y}^{(i)}\mid x)}
     {\pi_{\theta_{\text{old}}}(\mathbf{y}^{(i)}\mid x)} A^{(i)},
\right.
\\
&\quad\left.
\operatorname{clip}\!\left(
\frac{\pi_\theta(\mathbf{y}^{(i)}\mid x)}
     {\pi_{\theta_{\text{old}}}(\mathbf{y}^{(i)}\mid x)},
1-\epsilon,1+\epsilon
\right) A^{(i)}
\right).
\end{split}
\end{equation}
where $A$ denotes the group-relative advantage. Metrics of reasoning sequence length, format accuracy and proposition classification performance (i.e., precision and recall) are measured to create a reward signal during training. The joint objective is
\begin{equation}
\mathcal{L}=\alpha\mathcal{L}_{OPSD} + \beta\mathcal{L}_{GRPO}
\end{equation}
with $\alpha=0.01$ and $\beta=1.0$.

The knowledge base is refined with utility reinforcement. Each production rule $r$ has a utility $u_r$. Given predicted propositions $\hat P$, the compatible set is $\mathcal{M}(\hat P)=\{r:A_r\subseteq\hat P\}$, where $A_r$ contains the effective antecedents of $r$. A compatible rule is sampled according to
\begin{equation}
\Pr(r \mid \hat{P}) = \frac{\exp(u_r / \tau)}{\sum_{r' \in \mathcal{M}} \exp(u_{r'} / \tau)}
\end{equation}
Selecting a rule with the correct \textit{decision} output adds $R_+$ to its utility, whereas an incorrect consequent subtracts $R_-$. Compatible but unselected competitors receive a forgetting penalty $\sigma$. At inference, the highest-utility compatible rule supplies the terminal decision.

\subsection{Proposition Instructed Planner}
We adapt a Diffusion Transformer (DiT) as the continuous-action generator, following the conditional diffusion formulation of Diffusion-Planner \citep{zheng2025diffusion}. The decision retrieved from the knowledge base is mapped to an embedding $y\in\mathbb{R}^{D}$ with $D=192$. It modulates the trajectory tokens through Adaptive Layer Normalization (AdaLN):
\begin{equation}
   \mathbf{AdaLN}(z;y) = (1+\gamma(y))\odot \mathbf{LN}(z) + \beta(y)
\end{equation}
where $z$ is a noisy trajectory token and $\beta,\gamma$ are learned projections. For training, a normalized trajectory $x_0$ is perturbed at a random time $t$ using the VP-SDE marginal, and the planner predicts the clean trajectory directly:
\begin{equation}
\begin{aligned}
x_t &= \alpha_t x_0+\sigma_t\epsilon,\quad \epsilon\sim\mathcal{N}(0,I),\\
\mathcal{L}_{\mathrm{plan}}
&=\frac{\sum_{i=1}^{n}m_i\lVert\hat{x}_{0,i}(x_t,t,c)-x_{0,i}\rVert_2^2}
{\sum_{i=1}^{n}m_i},
\end{aligned}
\end{equation}
where $m_i$ masks invalid future frames. At inference, sampling starts from Gaussian noise and applies a second-order multistep DPM-Solver++ update. With $\lambda_k=\log(\alpha_k/\sigma_k)$, $h_k=\lambda_{k+1}-\lambda_k$, and $r_k=(\lambda_k-\lambda_{k-1})/h_k$, one update is
\begin{equation}
\begin{gathered}
D_k = (\hat{x}_0^k-\hat{x}_0^{k-1})/r_k,\\
\begin{aligned}
x^{k+1}
&=\frac{\sigma_{k+1}}{\sigma_k}x^k
-\alpha_{k+1}(e^{-h_k}-1)
\left(\hat{x}_0^k+\tfrac{1}{2}D_k\right).
\end{aligned}
\end{gathered}
\end{equation}
Ten solver steps followed by denoising to zero produce the final trajectory; the same symbolic condition is retained throughout the process.

\section{Experiments}
\subsection{Datasets and Experimental Setup}
We use the training split of DriveLMM-o1 \citep{ishaq2025drivelmm} to construct the driving knowledge base and nuScenes \citep{caesar2020nuscenes} to train and evaluate the trajectory planner. DriveLMM-o1 contains approximately 1,900 nuScenes frames and 18,000 visual question-answer pairs covering scene understanding, traffic prediction, and trajectory planning. Each pair includes a step-by-step reasoning trace, which provides natural-language experience for rule formalization, making it an ideal dataset for our application. Because multiple questions associated with the same scene may emphasize different safety objectives, we organize the extracted rules into three templates: \texttt{avoid\_collision}, \texttt{least\_likely\_incident}, and \texttt{safest\_action}. We utilize Gemini 3.1 Pro to instantiate the LLM nodes in the formalization workflow. The three templates share one proposition vocabulary, whose maximum numbers of \textit{scene}, \textit{via}, and \textit{decision} propositions are set to 64, 64, and 8, respectively. The workflow yields 1,892, 1,906, and 1,880 unique rules for the three templates, 5,678 rules in total. During formalization, 167 propositions across three types are proposed and 133 of them are accepted, resulting in an acceptance rate of 79.6\%. 5 propositions are initially rejected but eventually accepted, demonstrating some inconsistency. We split the formalized cases by scene index in a 7:1:2 ratio for proposition-model training, validation, and testing, thereby preventing images from the same scene from crossing splits. More details can be found in Appendix.

\groundingtables

The proposition-model corpus contains 5,735 formalized cases: 4,014 for training, 572 for validation, and 1,149 for testing. Figure~\ref{fig:prop_frequency} counts the frequency distribution of the propositions per template and across templates. The 64 \textit{scene} propositions form a pronounced long tail: the 16 most frequent propositions account for 68.9\% of all 17,845 mentions, and for 70.1\%, 70.7\%, and 80.6\% within the three templates. The most prevalent concepts are a $clear\_front\_path$ (31.2\% of cases), $surrounding\_vehicles$ (24.2\%), $nearby\_pedestrians$ (23.7\%), and $adjacent\_obstacles$ (22.6\%). This concentration motivates the top-$K$ proposition gating evaluated below.

\groundingtablethree

The planner follows the standard nuScenes split and is evaluated on the 150-scene validation set. It predicts six waypoints over a 3-second horizon at 2~Hz. The input comprises frozen patch features from six cameras extracted from the vision head of the proposition model, ego status, and up to three template-specific symbolic decisions. Unless stated otherwise, the knowledge base uses the learned utility snapshot with top-16 antecedent gating. We report displacement error (L2, meters) and collision rate (percent) under both the ST-P3 and UniAD aggregation metrics. ST-P3 averages errors up to each horizon, whereas UniAD reports the endpoint error at that horizon; values from the two metrics are therefore not interchangeable.

\subsection{Multimodal Proposition Grounding}
We use Qwen3.5-4B as proposition model to recognize \textit{scene} propositions from the six camera views. The model first undergoes SFT and is then optimized with OPSD and GRPO. Table~\ref{tab:rlvr_vs_sft} reports set-level metrics on the test split. Post-training raises greedy-decoding F1 from 0.404 to 0.472, a 16.8\% relative improvement. Beam search (with traces of 8) yields the highest precision, whereas majority voting yields the highest recall and F1. Because a missed antecedent prevents a valid rule from firing, recall is particularly important to the downstream symbolic reasoner. We therefore use majority voting with 16 rollouts and a 25\% acceptance threshold.

\begin{table*}[t]
\centering
\small
\setlength{\tabcolsep}{1.2pt}
\begin{tabular*}{\textwidth}{@{\extracolsep{\fill}}l*{16}{c}@{}}
\toprule
& \multicolumn{8}{c}{ST-P3 metric} & \multicolumn{8}{c}{UniAD metric} \\
\cmidrule(lr){2-9}\cmidrule(lr){10-17}
& \multicolumn{4}{c}{L2 (m) $\downarrow$} & \multicolumn{4}{c}{Collision (\%) $\downarrow$}
& \multicolumn{4}{c}{L2 (m) $\downarrow$} & \multicolumn{4}{c}{Collision (\%) $\downarrow$} \\
\cmidrule(lr){2-5}\cmidrule(lr){6-9}\cmidrule(lr){10-13}\cmidrule(lr){14-17}
Method & 1s & 2s & 3s & Avg. & 1s & 2s & 3s & Avg. & 1s & 2s & 3s & Avg. & 1s & 2s & 3s & Avg. \\
\midrule
\multicolumn{17}{c}{\textit{Non-autoregressive methods}} \\
\midrule
ST-P3 \citep{hu2022st} & 1.33 & 2.11 & 2.90 & 2.11 & 0.23 & 0.62 & 1.27 & 0.71 & -- & -- & -- & -- & -- & -- & -- & -- \\
VAD \citep{jiang2023vad} & 0.17 & 0.34 & 0.60 & 0.37 & 0.07 & 0.10 & 0.24 & 0.14 & -- & -- & -- & -- & -- & -- & -- & -- \\
Ego-MLP \citep{zhai2023rethinking} & 0.46 & 0.76 & 1.12 & 0.78 & 0.21 & 0.35 & 0.58 & 0.38 & -- & -- & -- & -- & -- & -- & -- & -- \\
UniAD \citep{hu2023planning} & 0.44 & 0.67 & 0.96 & 0.69 & 0.04 & 0.08 & 0.23 & 0.12 & 0.48 & 0.96 & 1.65 & 1.03 & 0.05 & 0.17 & 0.71 & 0.31 \\
InsightDrive \citep{song2025insightdrive} & 0.23 & 0.41 & 0.68 & 0.44 & 0.09 & 0.10 & 0.27 & 0.15 & 0.30 & 0.72 & 1.41 & 0.81 & 0.08 & 0.15 & 0.84 & 0.36 \\
FF \citep{hu2021safe} & -- & -- & -- & -- & -- & -- & -- & -- & 0.55 & 1.20 & 2.54 & 1.43 & 0.06 & 0.17 & 1.07 & 0.43 \\
EO \citep{khurana2022differentiable} & -- & -- & -- & -- & -- & -- & -- & -- & 0.67 & 1.36 & 2.78 & 1.60 & 0.04 & 0.09 & 0.88 & 0.33 \\
\midrule
\multicolumn{17}{c}{\textit{Autoregressive methods}} \\
\midrule
GPVL \citep{li2025generative} & 0.21 & 0.39 & 0.69 & 0.43 & 0.07 & 0.09 & 0.27 & 0.14 & -- & -- & -- & -- & -- & -- & -- & -- \\
DriveVLM \citep{tian2024drivevlm} & 0.18 & 0.34 & 0.68 & 0.40 & 0.10 & 0.22 & 0.45 & 0.27 & -- & -- & -- & -- & -- & -- & -- & -- \\
GPT-Driver \citep{mao2023gpt} & 0.20 & 0.40 & 0.70 & 0.44 & 0.04 & 0.12 & 0.36 & 0.17 & 0.27 & 0.74 & 1.52 & 0.84 & 0.07 & 0.15 & 1.10 & 0.44 \\
RDA-Driver \citep{huang2024making} & 0.17 & 0.37 & 0.69 & 0.40 & 0.01 & \textbf{0.05} & 0.26 & 0.10 & 0.23 & 0.73 & 1.54 & 0.80 & \textbf{0.00} & 0.13 & 0.83 & 0.32 \\
OmniDrive \citep{wang2025omnidrive} & 0.14 & 0.29 & 0.55 & 0.33 & \textbf{0.00} & 0.13 & 0.78 & 0.30 & -- & -- & -- & -- & -- & -- & -- & -- \\
EMMA \citep{hwang2024emma} & \textbf{0.14} & \textbf{0.29} & \textbf{0.54} & \textbf{0.32} & -- & -- & -- & -- & -- & -- & -- & -- & -- & -- & -- & -- \\
OpenEMMA \citep{xing2025openemma} & 1.45 & 3.21 & 3.76 & 2.81 & -- & -- & -- & -- & -- & -- & -- & -- & -- & -- & -- & -- \\
DME-Driver \citep{han2025dme} & -- & -- & -- & -- & -- & -- & -- & -- & 0.45 & 0.91 & 1.58 & 0.98 & 0.05 & 0.28 & \textbf{0.55} & 0.29 \\
ORION \citep{fu2025orion} & 0.17 & 0.31 & 0.55 & 0.34 & 0.05 & 0.25 & 0.80 & 0.37 & -- & -- & -- & -- & -- & -- & -- & -- \\
OpenDriveVLA \citep{zhou2026opendrivevla} & \textbf{0.14} & 0.30 & 0.55 & 0.33 & 0.02 & 0.07 & 0.22 & 0.10 & \textbf{0.19} & \textbf{0.58} & \textbf{1.24} & \textbf{0.67} & 0.02 & 0.18 & 0.70 & 0.30 \\
DrivePI \citep{liu2025drivepi} & 0.19 & 0.36 & 0.64 & 0.40 & \textbf{0.00} & \textbf{0.05} & 0.28 & 0.11 & -- & -- & -- & -- & -- & -- & -- & -- \\
\midrule
\method{}(ours) & 0.19 & 0.34 & 0.59 & 0.37 & 0.04 & \textbf{0.05} & \textbf{0.18} & \textbf{0.09} & 0.24 & 0.59 & 1.26 & 0.70 & 0.03 & \textbf{0.05} & 0.61 & \textbf{0.23} \\
\bottomrule
\end{tabular*}
\caption{Open-loop trajectory planning on nuScenes validation. Values for prior methods are extracted from corresponding papers \citep{zhou2026opendrivevla,liu2025drivepi,fu2025orion}. The \method{} row is computed from the specified v3 evaluation file. Bold highlights the best value or a tie within each column.}
\label{tab:planning_main}
\end{table*}

The proposition distribution is long-tailed relative to the approximately 5,000 training cases. Given the small scale of the dataset, it is hard to improve the model's classification probability on long-tail propositions. We then apply a top K gating strategy to filter out low frequency propositions, in order to prevent harm to the symbolic inference. Table~\ref{tab:topk_majvote} evaluates majority voting after retaining only the $K$ most frequent propositions within each template. Restricting the output space improves proposition recognition, with top-8 producing the highest F1 for all templates. This improvement alone does not determine the best symbolic configuration, however, because aggressive filtering also removes antecedents required to retrieve a rule.

\subsection{Symbolic Decision Inference}
Utility reinforcement utilizes the same data split as the preceding multimodal proposition grounding. Table~\ref{tab:kb_inference} evaluates terminal decision under proposition gating and rule-utility learning. Moderate gating helps even with zero utilities, showing that rare antecedents add ambiguity. Learned utilities yield a larger gain, raising full-space F1 from 0.5467 to 0.7398. Reinforced top-16 achieves the best F1 (0.7405) with a 1.5\% no-match rate; top-8 instead falls to 0.7069 F1 and 7.2\% no-match. We therefore use reinforced top-16 for downstream planning.

Under top-16 gating, 31,289 productions can be compiled by the ACT-R engine, with a redundant ratio of 6.33\%. Multi-decision activation rate on the test set is measured as 63.94\%.

\subsection{Trajectory Planning}
\paragraph{Implementation details.}
Qwen3.5-Vision patch tokens from the penultimate visual transformer block are projected from 1,024 to 192 dimensions and supplied to the planner through a cross-attention layer. The symbolic branch uses a separate $9\times192$ embedding table for each decision template (an extra embedding for cases with no compatible rule); active slot embeddings are summed so that the conditioning dimension remains constant across ablations. The resulting symbolic representation is fused with the diffusion timestep and ego status to modulate three DiT blocks through AdaLN. 

We optimize the $x_0$ prediction objective using AdamW with a learning rate of $5\times10^{-4}$. Training uses eight H20 GPUs, five warm-up epochs followed by cosine decay, and gradient clipping at 5. At inference, a second-order multistep DPM-Solver++ generates a trajectory in 10 denoising steps.

\paragraph{Comparison with prior methods.}
Table~\ref{tab:planning_main} presents the complete per-horizon comparison in the same format as the reference benchmark. The safety-oriented \method{} variant, which conditions only on \texttt{avoid\_collision}, obtains average collision rates of 0.2326\% under UniAD and 0.0899\% under ST-P3, achieving the best collision performance under these metrics among the compared methods. Its average L2 values are 0.6967~m and 0.3727~m, respectively. Thus, symbolic collision avoidance improves the principal safety metric without uniformly improving imitation error. 

\paragraph{Symbolic-slot ablation.}
Table~\ref{tab:slot_ablation} varies which decision templates condition an otherwise identical planner. Using only \texttt{avoid\_collision} (v3) gives the lowest collision rate under both metrics. By contrast, combining \texttt{avoid\_collision} with another template (v6 and v7) reduces L2 but increases collision. Removing the collision-focused slot from the three-template configuration increases the UniAD collision rate from 0.3046\% (v2) to 0.4320\% (v8). The highest rate occurs in v6 (0.4375\%). These results suggest that additional symbolic signals are not automatically complementary: broadly phrased safety objectives may conflict with the geometrically specific avoidance instruction, causing the planner to trade a sharper collision response for average imitation behavior.

\begin{table}[t]
\centering
\small
\setlength{\tabcolsep}{2.5pt}
\begin{tabular}{llcccc}
\toprule
Variant & Active templates & U-L2$\downarrow$ & U-Coll.$\downarrow$ & S-L2$\downarrow$ & S-Coll.$\downarrow$ \\
\midrule
v1 & None & 0.6957 & 0.3212 & 0.3734 & 0.1258 \\
v2 & All three & 0.6569 & 0.3046 & 0.3443 & 0.1325 \\
v3 & Avoid & 0.6967 & \textbf{0.2326} & 0.3727 & \textbf{0.0899} \\
v4 & Least likely & 0.6889 & 0.3932 & 0.3594 & 0.2128 \\
v5 & Safest & 0.7092 & 0.3212 & 0.3719 & 0.2114 \\
v6 & Avoid + least & \textbf{0.6421} & 0.4375 & \textbf{0.3417} & 0.1638 \\
v7 & Avoid + safest & 0.6492 & 0.4043 & 0.3425 & 0.1315 \\
v8 & Least + safest & 0.7201 & 0.4320 & 0.3731 & 0.1892 \\
\bottomrule
\end{tabular}
\caption{Decision-template ablation. U and S denote the UniAD and ST-P3 metrics.}
\label{tab:slot_ablation}
\end{table}

\paragraph{Does learned rule utility affect planning?}
To separate the benefit of rule-utility learning from the mere presence of a knowledge base, we replace the learned snapshot with zero utilities while keeping the planner and inputs fixed. As shown in Table~\ref{tab:utility_ablation}, UniAD collision for v3 rises from 0.2326\% to 0.3877\%, a 67\% relative degradation. v2 and v4 show the same direction, while v5 is an exception. The exception is consistent with the weak and highly concentrated \texttt{safest\_action} signal: learning a sharper rule preference is beneficial only when the template's decision semantics are aligned with the downstream objective.

\begin{table}[t]
\centering
\small
\setlength{\tabcolsep}{4pt}
\begin{tabular}{lccc}
\toprule
Variant & Learned util. $\downarrow$ & Zero util. $\downarrow$ & Relative change \\
\midrule
v2 (all three) & 0.3046 & 0.3710 & $+22\%$ \\
v3 (avoid only) & \textbf{0.2326} & 0.3877 & $+67\%$ \\
v4 (least only) & 0.3932 & 0.4365 & $+11\%$ \\
v5 (safest only) & 0.3212 & 0.2658 & $-17\%$ \\
\bottomrule
\end{tabular}
\caption{Effect of rule-utility learning on average UniAD collision (\%). Positive change means that replacing learned utilities with zero utilities degrades safety.}
\label{tab:utility_ablation}
\end{table}

\paragraph{Counterfactual symbolic intervention.}
We first test whether the best v3 planner responds meaningfully to its symbolic input. At inference time, we keep the trained planner and other input fixed, but replace the inferred symbolic decision with a random decision. Table~\ref{tab:counterfactual_random} shows that this intervention degrades all four planning metrics. UniAD L2 increases from 0.6967 to 1.0812~m and UniAD collision rate rises from 0.2326\% to 0.4541\%. Under ST-P3, L2 increases from 0.3727 to 0.6351~m, while collision rate climbs from 0.0899\% to 0.2160\%. The performance degradation demonstrates the importance of appropriate symbolic decisions.

\begin{table}[t]
\centering
\small
\setlength{\tabcolsep}{4pt}
\begin{tabular}{lcccc}
\toprule
Symbolic input & U-L2$\downarrow$ & U-Coll.$\downarrow$ & S-L2$\downarrow$ & S-Coll.$\downarrow$ \\
\midrule
Inferred decision & \textbf{0.6967} & \textbf{0.2326} & \textbf{0.3727} & \textbf{0.0899} \\
Random decision & 1.0812 & 0.4541 & 0.6351 & 0.2160 \\
\midrule
$\Delta$ & $+0.3845$ & $+0.2215$ & $+0.2624$ & $+0.1261$ \\
\bottomrule
\end{tabular}
\caption{Counterfactual intervention on the v3 planner. Only the symbolic decision is randomized.}
\label{tab:counterfactual_random}
\end{table}

We next perform a targeted decision sweep on the 50 validation cases with the highest per-sample UniAD collision rate. For each case, we replace the injected consequent with each of the 8 decisions, which emulates editing the fired symbolic rule while leaving the planner and all other inputs unchanged. Optimal decision reduces collision in 19/50 cases (38\%), always from 33.33\% to 0\% under UniAD metric and 5.56\% to 0\% under ST-P3 metric. Moreover, the collision-optimal decision differs from the original decision in 48/50 cases. These results show that a substantial fraction of the hardest failures are not unavoidable from the scene alone: changing the injected symbolic decision can redirect the same planner to a collision-free trajectory. 

\section{Discussion}
\paragraph{From inspectable knowledge to continuous action.}
The experiments support the central role of the symbolic interface at three levels. First, post-training improves multimodal proposition grounding, making explicit scene concepts a viable perceptual representation. Second, utility learning raises terminal decision F1 from 0.6298 to 0.7405 in the selected top-16 setting. Third, replacing learned utilities with a uniform alternative substantially degrades the downstream collision rate for the collision-focused planner. Together, these observations trace an empirical path from natural-language experience, through grounded propositions and selected rules, to a measurable change in continuous trajectory quality.

\paragraph{Interpretability and extensibility.}
Unlike an unconstrained language rationale, each inference of \method~ can be audited as a sequence of predicted propositions, matched rule antecedents, learned utilities, a selected consequent, and a generated trajectory. Also, the knowledge base expands incrementally during data construction and is also editable without retraining the proposition vocabulary or planner whenever a new rule reuses existing symbols, making it applicable to dynamic and online environment. This could bring insight to futuristic continual learning for symbolic systems.

\section{Conclusion}
We presented \method{}, an adaptive multimodal neuro-symbolic system that converts natural-language experience into an expandable production-rule knowledge base, grounds rule antecedents in multi-camera observations, and uses utility-selected symbolic decisions to condition continuous diffusion planning. Our model achieves outstanding performance on nuScenes benchmark in terms of average collision rate metric. The utility ablation further shows that the quality of symbolic arbitration affects downstream performance. These results demonstrate a practical, inspectable bridge from adaptively learned symbolic knowledge to continuous action.

\section*{Acknowledgments}
This work was supported in part by the National Natural Science Foundation of China under Grants T2192933 and 62476270.
\bibliography{nsdrive_aaai27_refs}

\begin{thebibliography}{46}
\providecommand{\natexlab}[1]{#1}

\bibitem[{Anderson and Lebiere(2014)}]{anderson2014atomic}
Anderson, J.~R.; and Lebiere, C.~J. 2014.
\newblock \emph{The atomic components of thought}.
\newblock Psychology Press.

\bibitem[{Caesar et~al.(2020)Caesar, Bankiti, Lang, Vora, Liong, Xu, Krishnan,
  Pan, Baldan, and Beijbom}]{caesar2020nuscenes}
Caesar, H.; Bankiti, V.; Lang, A.~H.; Vora, S.; Liong, V.~E.; Xu, Q.; Krishnan,
  A.; Pan, Y.; Baldan, G.; and Beijbom, O. 2020.
\newblock nuscenes: A multimodal dataset for autonomous driving.
\newblock In \emph{Proceedings of the IEEE/CVF conference on computer vision
  and pattern recognition}, 11621--11631.

\bibitem[{Deng et~al.(2026)Deng, Li, Zhang, and Ye}]{deng2026nl2ca}
Deng, Z.; Li, Y.; Zhang, R.; and Ye, P. 2026.
\newblock Nl2ca: Auto-formalizing cognitive decision-making from natural
  language using an unsupervised criticnl2ltl framework.
\newblock In \emph{Proceedings of the AAAI Conference on Artificial
  Intelligence}, volume~40, 1766--1773.

\bibitem[{Dong et~al.(2025)Dong, Lu, Chen, Zhang, Liu, Liu, Chen, Wang, and
  Cai}]{dong2025end}
Dong, W.; Lu, S.; Chen, X.; Zhang, S.; Liu, Q.; Liu, Z.; Chen, L.; Wang, H.;
  and Cai, Y. 2025.
\newblock End-to-End Autonomous Driving: From Classic Paradigm to Large Model
  Empowerment—A Comprehensive Survey.
\newblock \emph{IEEE Internet of Things Journal}, 13(3): 3870--3898.

\bibitem[{Feng et~al.(2023)Feng, Xu, Hao, Sharma, Shen, Zhao, and
  Chen}]{feng2023language}
Feng, J.; Xu, R.; Hao, J.; Sharma, H.; Shen, Y.; Zhao, D.; and Chen, W. 2023.
\newblock Language models can be logical solvers.
\newblock \emph{arXiv preprint arXiv:2311.06158}.

\bibitem[{Fu et~al.(2025)Fu, Zhang, Zhao, Cui, Liang, Zhang, Zhang, Xie, Wang,
  and Bai}]{fu2025orion}
Fu, H.; Zhang, D.; Zhao, Z.; Cui, J.; Liang, D.; Zhang, C.; Zhang, D.; Xie, H.;
  Wang, B.; and Bai, X. 2025.
\newblock Orion: A holistic end-to-end autonomous driving framework by
  vision-language instructed action generation.
\newblock In \emph{Proceedings of the IEEE/CVF International Conference on
  Computer Vision}, 24823--24834.

\bibitem[{Garcez et~al.(2015)Garcez, Besold, De~Raedt, F{\"o}ldiak, Hitzler,
  Icard, K{\"u}hnberger, Lamb, Miikkulainen, and Silver}]{garcez2015neural}
Garcez, A. S.~d.; Besold, T.~R.; De~Raedt, L.; F{\"o}ldiak, P.; Hitzler, P.;
  Icard, T.; K{\"u}hnberger, K.-U.; Lamb, L.~C.; Miikkulainen, R.; and Silver,
  D.~L. 2015.
\newblock Neural-Symbolic Learning and Reasoning: Contributions and Challenges.
\newblock In \emph{AAAI Spring Symposia}, 18--21.

\bibitem[{Gou et~al.(2024)Gou, Shao, Gong, Yang, Huang, Duan, Chen
  et~al.}]{gou2024tora}
Gou, Z.; Shao, Z.; Gong, Y.; Yang, Y.; Huang, M.; Duan, N.; Chen, W.; et~al.
  2024.
\newblock Tora: A tool-integrated reasoning agent for mathematical problem
  solving.
\newblock In \emph{International Conference on Learning Representations},
  volume 2024, 48362--48395.

\bibitem[{Guo et~al.(2025)Guo, Yang, Zhang, Song, Wang, Zhu, Xu, Zhang, Ma, Bi
  et~al.}]{guo2025deepseek}
Guo, D.; Yang, D.; Zhang, H.; Song, J.; Wang, P.; Zhu, Q.; Xu, R.; Zhang, R.;
  Ma, S.; Bi, X.; et~al. 2025.
\newblock Deepseek-r1: Incentivizing reasoning capability in llms via
  reinforcement learning.
\newblock \emph{arXiv preprint arXiv:2501.12948}.

\bibitem[{Han et~al.(2025)Han, Guo, Xu, and Shen}]{han2025dme}
Han, W.; Guo, D.; Xu, C.-Z.; and Shen, J. 2025.
\newblock Dme-driver: Integrating human decision logic and 3d scene perception
  in autonomous driving.
\newblock In \emph{Proceedings of the AAAI Conference on Artificial
  Intelligence}, volume~39, 3347--3355.

\bibitem[{Hu et~al.(2021)Hu, Huang, Dolan, Held, and Ramanan}]{hu2021safe}
Hu, P.; Huang, A.; Dolan, J.; Held, D.; and Ramanan, D. 2021.
\newblock Safe local motion planning with self-supervised freespace
  forecasting.
\newblock In \emph{Proceedings of the IEEE/CVF Conference on Computer Vision
  and Pattern Recognition}, 12732--12741.

\bibitem[{Hu et~al.(2022{\natexlab{a}})Hu, Chen, Wu, Li, Yan, and
  Tao}]{hu2022st}
Hu, S.; Chen, L.; Wu, P.; Li, H.; Yan, J.; and Tao, D. 2022{\natexlab{a}}.
\newblock St-p3: End-to-end vision-based autonomous driving via
  spatial-temporal feature learning.
\newblock In \emph{European Conference on Computer Vision}, 533--549. Springer.

\bibitem[{Hu et~al.(2023)Hu, Yang, Chen, Li, Sima, Zhu, Chai, Du, Lin, Wang
  et~al.}]{hu2023planning}
Hu, Y.; Yang, J.; Chen, L.; Li, K.; Sima, C.; Zhu, X.; Chai, S.; Du, S.; Lin,
  T.; Wang, W.; et~al. 2023.
\newblock Planning-oriented autonomous driving.
\newblock In \emph{Proceedings of the IEEE/CVF conference on computer vision
  and pattern recognition}, 17853--17862.

\bibitem[{Hu et~al.(2022{\natexlab{b}})Hu, Xu, Yu, Wang, Yang, Zhu, Chang, and
  Sun}]{hu2022empowering}
Hu, Z.; Xu, Y.; Yu, W.; Wang, S.; Yang, Z.; Zhu, C.; Chang, K.-W.; and Sun, Y.
  2022{\natexlab{b}}.
\newblock Empowering language models with knowledge graph reasoning for
  open-domain question answering.
\newblock In \emph{Proceedings of the 2022 Conference on Empirical Methods in
  Natural Language Processing}, 9562--9581.

\bibitem[{Huang et~al.(2024)Huang, Tang, Chen, Lin, Jie, Ma, Wang, and
  Liang}]{huang2024making}
Huang, Z.; Tang, T.; Chen, S.; Lin, S.; Jie, Z.; Ma, L.; Wang, G.; and Liang,
  X. 2024.
\newblock Making large language models better planners with reasoning-decision
  alignment.
\newblock In \emph{European Conference on Computer Vision}, 73--90. Springer.

\bibitem[{Hwang et~al.(2024)Hwang, Xu, Lin, Hung, Ji, Choi, Huang, He,
  Covington, Sapp et~al.}]{hwang2024emma}
Hwang, J.-J.; Xu, R.; Lin, H.; Hung, W.-C.; Ji, J.; Choi, K.; Huang, D.; He,
  T.; Covington, P.; Sapp, B.; et~al. 2024.
\newblock Emma: End-to-end multimodal model for autonomous driving.
\newblock \emph{arXiv preprint arXiv:2410.23262}.

\bibitem[{Ishaq et~al.(2025)Ishaq, Lahoud, More, Thawakar, Thawkar,
  Dissanayake, Ahsan, Li, Khan, Cholakkal et~al.}]{ishaq2025drivelmm}
Ishaq, A.; Lahoud, J.; More, K.; Thawakar, O.; Thawkar, R.; Dissanayake, D.;
  Ahsan, N.; Li, Y.; Khan, F.~S.; Cholakkal, H.; et~al. 2025.
\newblock Drivelmm-o1: A step-by-step reasoning dataset and large multimodal
  model for driving scenario understanding.
\newblock In \emph{2025 IEEE/RSJ International Conference on Intelligent Robots
  and Systems (IROS)}, 20501--20508. IEEE.

\bibitem[{Jiang et~al.(2023)Jiang, Chen, Xu, Liao, Chen, Zhou, Zhang, Liu,
  Huang, and Wang}]{jiang2023vad}
Jiang, B.; Chen, S.; Xu, Q.; Liao, B.; Chen, J.; Zhou, H.; Zhang, Q.; Liu, W.;
  Huang, C.; and Wang, X. 2023.
\newblock Vad: Vectorized scene representation for efficient autonomous
  driving.
\newblock In \emph{Proceedings of the IEEE/CVF International Conference on
  Computer Vision}, 8340--8350.

\bibitem[{Khurana et~al.(2022)Khurana, Hu, Dave, Ziglar, Held, and
  Ramanan}]{khurana2022differentiable}
Khurana, T.; Hu, P.; Dave, A.; Ziglar, J.; Held, D.; and Ramanan, D. 2022.
\newblock Differentiable raycasting for self-supervised occupancy forecasting.
\newblock In \emph{European Conference on Computer Vision}, 353--369. Springer.

\bibitem[{Koh et~al.(2020)Koh, Nguyen, Tang, Mussmann, Pierson, Kim, and
  Liang}]{koh2020concept}
Koh, P.~W.; Nguyen, T.; Tang, Y.~S.; Mussmann, S.; Pierson, E.; Kim, B.; and
  Liang, P. 2020.
\newblock Concept bottleneck models.
\newblock In \emph{International conference on machine learning}, 5338--5348.
  PMLR.

\bibitem[{Laird(2019)}]{laird2019soar}
Laird, J.~E. 2019.
\newblock \emph{The Soar cognitive architecture}.
\newblock MIT press.

\bibitem[{Li et~al.(2025)Li, Wang, Li, Liao, He, and Peng}]{li2025generative}
Li, T.; Wang, H.; Li, X.; Liao, W.; He, T.; and Peng, P. 2025.
\newblock Generative planning with 3d-vision language pre-training for
  end-to-end autonomous driving.
\newblock In \emph{Proceedings of the AAAI Conference on Artificial
  Intelligence}, volume~39, 4950--4958.

\bibitem[{Li et~al.(2024)Li, Qi, Zhu, Lv, and Ye}]{li2024interpretable}
Li, Y.; Qi, H.; Zhu, F.; Lv, Y.; and Ye, P. 2024.
\newblock Interpretable autonomous driving model based on cognitive
  reinforcement learning.
\newblock In \emph{2024 IEEE Intelligent Vehicles Symposium (IV)}, 515--520.
  IEEE.

\bibitem[{Liu et~al.(2025)Liu, Huang, Yang, Yan, Wang, Hou, Lin, Bai, and
  Zhao}]{liu2025drivepi}
Liu, Z.; Huang, R.; Yang, R.; Yan, S.; Wang, Z.; Hou, L.; Lin, D.; Bai, X.; and
  Zhao, H. 2025.
\newblock DrivePI: Spatial-aware 4D MLLM for Unified Autonomous Driving
  Understanding, Perception, Prediction and Planning.
\newblock \emph{arXiv preprint arXiv:2512.12799}.

\bibitem[{Manhaeve et~al.(2019)Manhaeve, Dumancic, Kimmig, Demeester, and
  Raedt}]{manhaeve2019deepproblog}
Manhaeve, R.; Dumancic, S.; Kimmig, A.; Demeester, T.; and Raedt, L.~D. 2019.
\newblock DeepProbLog: Neural probabilistic logic programming.
\newblock \emph{CoRR}.

\bibitem[{Mao et~al.(2023)Mao, Qian, Ye, Zhao, and Wang}]{mao2023gpt}
Mao, J.; Qian, Y.; Ye, J.; Zhao, H.; and Wang, Y. 2023.
\newblock GPT-Driver: Learning to Drive with GPT.
\newblock In \emph{NeurIPS 2023 Foundation Models for Decision Making
  Workshop}.

\bibitem[{Pan et~al.(2023)Pan, Albalak, Wang, and Wang}]{pan2023logic}
Pan, L.; Albalak, A.; Wang, X.; and Wang, W. 2023.
\newblock Logic-lm: Empowering large language models with symbolic solvers for
  faithful logical reasoning.
\newblock In \emph{Findings of the Association for Computational Linguistics:
  EMNLP 2023}, 3806--3824.

\bibitem[{Peng et~al.(2020)Peng, Yang, Chen, and Ma}]{peng2020first}
Peng, Z.; Yang, J.; Chen, T.-H.; and Ma, L. 2020.
\newblock A first look at the integration of machine learning models in complex
  autonomous driving systems: A case study on apollo.
\newblock In \emph{Proceedings of the 28th ACM Joint Meeting on European
  Software Engineering Conference and Symposium on the Foundations of Software
  Engineering}, 1240--1250.

\bibitem[{Poesia et~al.(2023)Poesia, Gandhi, Zelikman, and
  Goodman}]{poesia2023certified}
Poesia, G.; Gandhi, K.; Zelikman, E.; and Goodman, N.~D. 2023.
\newblock Certified deductive reasoning with language models.
\newblock \emph{arXiv preprint arXiv:2306.04031}.

\bibitem[{Shao et~al.(2024)Shao, Hu, Wang, Song, Waslander, Liu, and
  Li}]{shao2024lmdrive}
Shao, H.; Hu, Y.; Wang, L.; Song, G.; Waslander, S.~L.; Liu, Y.; and Li, H.
  2024.
\newblock Lmdrive: Closed-loop end-to-end driving with large language models.
\newblock In \emph{Proceedings of the IEEE/CVF conference on computer vision
  and pattern recognition}, 15120--15130.

\bibitem[{Song et~al.(2025)Song, Guo, Peng, Wei, Wu, and
  Chen}]{song2025insightdrive}
Song, R.; Guo, X.; Peng, Y.; Wei, Q.; Wu, H.; and Chen, L. 2025.
\newblock InsightDrive: Insight scene representation for end-to-end autonomous
  driving.
\newblock \emph{arXiv preprint arXiv:2503.13047}.

\bibitem[{Sun et~al.(2021)Sun, Sun, Han, and Zhou}]{sun2021nsps}
Sun, J.; Sun, H.; Han, T.; and Zhou, B. 2021.
\newblock Neuro-Symbolic Program Search for Autonomous Driving Decision Module
  Design.
\newblock In \emph{Proceedings of the Conference on Robot Learning}, volume 155
  of \emph{Proceedings of Machine Learning Research}.

\bibitem[{Tian et~al.(2024)Tian, Gu, Li, Liu, Wang, Zhao, Zhan, Jia, Lang, and
  Zhao}]{tian2024drivevlm}
Tian, X.; Gu, J.; Li, B.; Liu, Y.; Wang, Y.; Zhao, Z.; Zhan, K.; Jia, P.; Lang,
  X.; and Zhao, H. 2024.
\newblock Drivevlm: The convergence of autonomous driving and large
  vision-language models.
\newblock \emph{arXiv preprint arXiv:2402.12289}.

\bibitem[{Trinh et~al.(2024)Trinh, Wu, Le, He, and Luong}]{trinh2024solving}
Trinh, T.~H.; Wu, Y.; Le, Q.~V.; He, H.; and Luong, T. 2024.
\newblock Solving olympiad geometry without human demonstrations.
\newblock \emph{Nature}, 625(7995): 476--482.

\bibitem[{Urmson et~al.(2008)Urmson, Anhalt, Bagnell, Baker, Bittner, Clark,
  Dolan, Duggins, Galatali, Geyer et~al.}]{urmson2008autonomous}
Urmson, C.; Anhalt, J.; Bagnell, D.; Baker, C.; Bittner, R.; Clark, M.~N.;
  Dolan, J.; Duggins, D.; Galatali, T.; Geyer, C.; et~al. 2008.
\newblock Autonomous driving in urban environments: Boss and the urban
  challenge.
\newblock \emph{Journal of field Robotics}, 25(8): 425--466.

\bibitem[{Wang et~al.(2025)Wang, Yu, Jiang, Lan, Shi, Chang, Kautz, Li, and
  Alvarez}]{wang2025omnidrive}
Wang, S.; Yu, Z.; Jiang, X.; Lan, S.; Shi, M.; Chang, N.; Kautz, J.; Li, Y.;
  and Alvarez, J.~M. 2025.
\newblock Omnidrive: A holistic vision-language dataset for autonomous driving
  with counterfactual reasoning.
\newblock In \emph{Proceedings of the computer vision and pattern recognition
  conference}, 22442--22452.

\bibitem[{Westhofen et~al.(2022)Westhofen, Neurohr, Butz, Scholtes, and
  Schuldes}]{westhofen2022using}
Westhofen, L.; Neurohr, C.; Butz, M.; Scholtes, M.; and Schuldes, M. 2022.
\newblock Using ontologies for the formalization and recognition of criticality
  for automated driving.
\newblock \emph{IEEE Open Journal of Intelligent Transportation Systems}, 3:
  519--538.

\bibitem[{Xing et~al.(2025)Xing, Qian, Wang, Hua, Tian, Zhou, and
  Tu}]{xing2025openemma}
Xing, S.; Qian, C.; Wang, Y.; Hua, H.; Tian, K.; Zhou, Y.; and Tu, Z. 2025.
\newblock Openemma: Open-source multimodal model for end-to-end autonomous
  driving.
\newblock In \emph{Proceedings of the Winter Conference on Applications of
  Computer Vision}, 1001--1009.

\bibitem[{Yang et~al.(2025)Yang, Shao, Guo, Zhang, Zhou, Jia, Dai, and
  Li}]{yang2025neuro}
Yang, X.-W.; Shao, J.-J.; Guo, L.-Z.; Zhang, B.-W.; Zhou, Z.; Jia, L.-H.; Dai,
  W.-Z.; and Li, Y.-F. 2025.
\newblock Neuro-symbolic artificial intelligence: towards improving the
  reasoning abilities of large language models.
\newblock In \emph{Proceedings of the Thirty-Fourth International Joint
  Conference on Artificial Intelligence}, 10770--10778.

\bibitem[{Yi et~al.(2018)Yi, Wu, Gan, Torralba, Kohli, and
  Tenenbaum}]{yi2018neural}
Yi, K.; Wu, J.; Gan, C.; Torralba, A.; Kohli, P.; and Tenenbaum, J. 2018.
\newblock Neural-symbolic vqa: Disentangling reasoning from vision and language
  understanding.
\newblock \emph{Advances in neural information processing systems}, 31.

\bibitem[{Zhai et~al.(2023)Zhai, Feng, Du, Mao, Liu, Tan, Zhang, Ye, and
  Wang}]{zhai2023rethinking}
Zhai, J.-T.; Feng, Z.; Du, J.; Mao, Y.; Liu, J.-J.; Tan, Z.; Zhang, Y.; Ye, X.;
  and Wang, J. 2023.
\newblock Rethinking the open-loop evaluation of end-to-end autonomous driving
  in nuscenes.
\newblock \emph{arXiv preprint arXiv:2305.10430}.

\bibitem[{Zhao et~al.(2025)Zhao, Wu, Deng, Xu, Gao, and Burke}]{zhao2025survey}
Zhao, J.; Wu, Y.; Deng, R.; Xu, S.; Gao, J.; and Burke, A. 2025.
\newblock A survey of autonomous driving from a deep learning perspective.
\newblock \emph{ACM Computing Surveys}, 57(10): 1--60.

\bibitem[{Zhao et~al.(2017)Zhao, Ichise, Liu, Mita, and
  Sasaki}]{zhao2017ontology}
Zhao, L.; Ichise, R.; Liu, Z.; Mita, S.; and Sasaki, Y. 2017.
\newblock Ontology-based driving decision making: A feasibility study at
  uncontrolled intersections.
\newblock \emph{IEICE TRANSACTIONS on Information and Systems}, 100(7):
  1425--1439.

\bibitem[{Zhao et~al.(2026)Zhao, Xie, Liu, Huang, Pang, Chen, and
  Grover}]{zhao2026self}
Zhao, S.; Xie, Z.; Liu, M.; Huang, J.; Pang, G.; Chen, F.; and Grover, A. 2026.
\newblock Self-Distilled Reasoner: On-Policy Self-Distillation for Large
  Language Models.
\newblock \emph{arXiv preprint arXiv:2601.18734}.

\bibitem[{Zheng et~al.(2025)Zheng, Liang, Zheng, Zheng, Mao, Li, Gu, Ai, Li,
  Zhan et~al.}]{zheng2025diffusion}
Zheng, Y.; Liang, R.; Zheng, K.; Zheng, J.; Mao, L.; Li, J.; Gu, W.; Ai, R.;
  Li, S.; Zhan, X.; et~al. 2025.
\newblock Diffusion-based planning for autonomous driving with flexible
  guidance.
\newblock In \emph{International conference on learning representations},
  volume 2025, 37207--37227.

\bibitem[{Zhou et~al.(2026)Zhou, Han, Yang, Ma, Tresp, and
  Knoll}]{zhou2026opendrivevla}
Zhou, X.; Han, X.; Yang, F.; Ma, Y.; Tresp, V.; and Knoll, A. 2026.
\newblock Opendrivevla: Towards end-to-end autonomous driving with large vision
  language action model.
\newblock In \emph{Proceedings of the AAAI Conference on Artificial
  Intelligence}, volume~40, 13782--13790.

\end{thebibliography}

\clearpage
\begingroup
\pdfhorigin=0pt
\pdfvorigin=0pt
\newcount\suppage
\suppage=1
\loop
  \shipout\hbox{\includegraphics[page=\the\suppage,width=\paperwidth]{supplement.pdf}}
  \advance\suppage by 1
\ifnum\suppage<12
\repeat
\endgroup
\end{document}